\documentclass{article}

\usepackage[preprint]{neurips_2023}
\usepackage[utf8]{inputenc}
\usepackage[T1]{fontenc}
\usepackage{url}
\usepackage{booktabs}
\usepackage{threeparttable}
\usepackage{amsfonts}
\usepackage{amsmath}
\usepackage{amssymb}
\usepackage{nicefrac}
\usepackage{microtype}
\usepackage{xcolor}
\usepackage[colorlinks=true,
            linkcolor=blue,
            citecolor=blue,
            urlcolor=blue]{hyperref}
\usepackage{graphicx}
\usepackage{placeins}
\graphicspath{{assets/}}
\usepackage{xspace}

\newcommand{\timeh}{TimeH2O\xspace}
\newcommand{\timehv}{TimeH2O-v1\xspace}

\title{TimeH2O: A Foundation Model for\\Time Series Forecasting}
\author{
  TimeH2O Team, H2O.ai\\[6pt]
  \normalfont Branden Murray
  $\quad$Brendan Artley
  $\quad$Fatih Ozturk
  $\quad$Laura Fink
  $\quad$Mark Landry\\
  \normalfont Mathias M\"uller
  $\quad$Olivier Grellier
  $\quad$Pascal Pfeiffer
  $\quad$Sri Satish Ambati\\[2pt]
  \normalfont\small in alphabetical order\\[2pt]
  \texttt{\{firstname.lastname, sri\}@h2o.ai}
}

\begin{document}

\maketitle

\begin{abstract}
We present \timeh, a foundation model for zero-shot probabilistic forecasting trained on a mixture of real time series and series drawn from a prior over temporal causal models. Each draw from this prior specifies how patterns such as trends and seasonal cycles evolve within a series and how changes in one series propagate to another. As a prior-data fitted network, \timeh learns to estimate future quantiles from the observed history of each series. A decoder predicts contiguous spans of withheld values, so a single training series supplies prediction targets at several forecast origins and lead times. A separately trained adapter lets \timeh use covariates known over the forecast horizon. As of October 2026, \timehv ranks first on the official fev-bench leaderboard, with a skill score of 50.83\% and a win rate of 91.9\%. A synthetic-only variant reaches 49.79\% skill. On GIFT-Eval, \timehv achieves the lowest relative MASE (0.654) and CRPS (0.441) among zero-shot foundation models.
\end{abstract}

\section{Introduction}
\label{sec:introduction}

Classical forecasting methods encode assumptions about how the past informs the future. In an early autoregressive model, \citet{yule1927periodicities} described sunspot fluctuations using a dependence on the two preceding observations. \citet{box1968forecasting} developed the more general autoregressive integrated moving average (ARIMA) framework, and \citet{winters1960forecasting} used exponential smoothing to track changes in level, trend, and seasonality. These methods can be fitted to individual series. When several series are available, observations can also be pooled to estimate shared dynamics, as \citet{balestra1966pooling} did in a model of natural gas demand across US states. The same principle underlies global neural forecasting models such as DeepAR, which fits one autoregressive network to a collection of related series \citep{salinas2017deepar}. Extending this idea across datasets poses a further question. Can a model learn enough about prediction across tasks to forecast a new series directly from its history, without estimating a new set of parameters?

Prior-data fitted networks (PFNs) approach this question by learning a prediction rule across many tasks. A data-generating process is sampled from a prior distribution \citep{mueller2022pfn}, and the series it generates supplies both the observations presented to the network and the withheld values it must predict. Over many such draws, the network learns to approximate the posterior predictive distribution of the withheld values given the observed context. TabPFN demonstrated the effectiveness of this approach for tabular prediction \citep{hollmann2023tabpfn,hollmann2025tabpfn}. Its application to forecasting, with time points represented as rows and temporal information supplied through features, shows how far a tabular prior can transfer \citep{hoo2025tabpfnts}. Forecasting also admits a more direct construction. A temporal process sampled from a prior can generate series with delayed effects, for example a demand that responds to a price change several weeks later. Choosing where to begin a forecast (the forecast origin) divides the series into a history and a future governed by the same dynamics. ForecastPFN showed that training on tasks constructed from synthetic series can support zero-shot forecasting on real data \citep{dooley2023forecastpfn}.

Since 2024, several studies have shown that time series foundation models trained across domains can transfer to unseen datasets. TimesFM and Chronos obtained competitive zero-shot forecasts with quite different representations of a series. TimesFM grouped consecutive observations into patches, while Chronos encoded individual values as discrete tokens \citep{das2024timesfm,ansari2024chronos}. In parallel, Moirai addressed a constraint that arises when training across datasets, where the number of measured variables can change from one dataset to the next \citep{woo2024moirai}. Subsequent models brought more of the structure of a forecasting task into pretraining. TiRex varied how far ahead the model had to predict by masking consecutive patches \citep{auer2025tirex}. Toto learned relationships among metrics recorded together in computer systems \citep{cohen2025toto}, while Chronos-2 generated multivariate training tasks in which related series could inform a prediction \citep{ansari2025chronos2}. Timestral took the use of synthetic data further by completing its initial pretraining entirely on generated series \citep{timestral}. This raises the question of how well a time series foundation model trained solely on synthetic data generalizes to real-world data.

We present \timeh, a time series foundation model for probabilistic forecasting, pretrained on real series and on series generated by temporal causal models drawn from a prior. The generated series combine trends, seasonal cycles, and abrupt changes and can depend on one another. A decoder-only transformer reads each history in patches of two to sixteen observations, so the same weights support several patch sizes. We train it to forecast across contiguous spans of masked patches \citep{auer2025tirex} and build flip equivariance into its layers, so that jointly reflecting the numerical inputs reflects the forecast and exchanges its upper and lower quantiles. After univariate pretraining, we freeze the backbone and train an adapter to use known-future covariates. We evaluate zero-shot point and probabilistic forecasts on fev-bench and GIFT-Eval \citep{shchur2025fevbench,aksu2024gifteval}. In the 23 October 2026 comparison (Table~\ref{tab:benchmark-results}), \timehv ranks first on fev-bench and achieves the lowest MASE and CRPS among zero-shot foundation models on GIFT-Eval.

\section{Background}
\label{sec:background}

\subsection{Prior-data fitted networks}
\label{sec:ppd}
A PFN is trained on datasets drawn from a prior and learns to approximate its posterior predictive distribution (PPD)~\citep{mueller2022pfn},
\begin{equation}
  p(y_{C+1:C+H}\mid\mathcal{D})
  = \int p(y_{C+1:C+H}\mid\mathcal{D},\phi)\,p(\phi\mid\mathcal{D})\,d\phi.
  \label{eq:ppd}
\end{equation}
Here, $\mathcal{D}=(y_{1:C},X)$ denotes the context, the observed history of the last $C$ steps together with the covariates $X$, and $y_{C+1:C+H}$ denotes the target values over a forecast horizon of $H$ steps. The process that generated the context is unknown, and each hypothesis $\phi$ is a candidate for it. A rise in demand over several weeks, for instance, might reflect sustained growth or the approach of a seasonal peak, and each of these explanations is a hypothesis. If $\phi$ were known to be true, the forecast would be its predictive distribution $p(y_{C+1:C+H}\mid\mathcal{D},\phi)$, which describes how probable any range of future values is. Since no hypothesis is known to be true, the PPD weights every hypothesis by how plausible it is.

Bayes' rule determines how plausible each hypothesis is~\citep{bishop2006pattern}. Before any data are observed, the prior $p(\phi)$ expresses how probable a hypothesis is considered to be, and in a PFN, the training datasets are drawn according to it. The observed context updates this belief through the likelihood $p(\mathcal{D}\mid\phi)$. For a continuous history, this is the density under hypothesis $\phi$ evaluated at the observed history. A demand series whose rise begins to flatten, for instance, is more likely under an approaching seasonal peak than under sustained growth. Combining both gives the posterior $p(\phi\mid\mathcal{D})\propto p(\mathcal{D}\mid\phi)\,p(\phi)$, which favors hypotheses that are probable a priori and explain the context well, and the PPD averages the forecasts of all hypotheses under this weight. Evaluating it exactly would require integrating over every hypothesis in the support of the prior, which is intractable for any prior broad enough to cover the processes behind real series.

PFNs avoid this integral by learning the PPD instead of computing it~\citep{mueller2022pfn}. Each pretraining dataset is drawn according to the prior, and forecasting tasks are formed by splitting its series into a history and a forecast horizon. The network learns to predict target values over the horizon given the history and any available covariates. Because the network never sees which process generated a dataset, it can only forecast well by inferring from the context which hypotheses are plausible, which is exactly what the posterior expresses. Under the log-likelihood loss, the expected loss over datasets drawn from the prior equals, up to an additive constant, the expected Kullback--Leibler divergence between the PPD and the network's forecast. This loss is therefore minimized by the PPD whenever the network can represent it. The only requirement on the prior is that datasets can be sampled from it~\citep{mueller2022pfn}. The cost of this inference is paid once during training, and a new series requires only a single forward pass, without any fitting. The flip side is that only hypotheses in the support of the prior contribute to what the network learns.

The prior is therefore the model's assumption about the world, and its composition shapes the forecasts in three ways. Bayesian inference assumes that the true process lies within the support of the prior, and a hypothesis outside it receives no posterior weight, however well it would explain the context~\citep[Sec.~3.4]{bishop2006pattern}. Without seasonal hypotheses, for example, a rise in demand can never be attributed to an approaching seasonal peak. If the true process lies outside the support, the posterior concentrates with growing data on the hypothesis closest to it in Kullback--Leibler divergence, and its credible sets can understate the uncertainty~\citep{kleijn2012bernstein}. Breadth alone does not help either, since without a priori assumptions the context gives no rational basis for forecasting the horizon~\citep[Sec.~2.7.3]{mitchell1997machine}. A useful prior therefore places its mass on many distinct hypotheses, each plausible for real-world time series.

\timeh builds on this framework in two respects. Its prior mixes a distribution over temporal causal models with the empirical distribution of a public corpus of real-world time series (Section~\ref{sec:prior}), since real series contribute dynamics that the temporal causal models may not cover, as in Real-TabPFN~\citep{garg2025realtabpfn}. Equation~\eqref{eq:ppd} describes the joint distribution of future values across the forecast horizon. At each forecast step, a conditional quantile at level $\tau$ minimizes the expected pinball loss at that level~\citep{gneiting2011making}. \timeh estimates nine such marginal quantiles per step using the spread-weighted loss described in Section~\ref{sec:training-loss}.

\subsection{Temporal causal models}
\label{sec:tcm}
Many time series arise from processes that act on one another over time. Demand responds to prices and promotions, electricity load follows temperature, and every series carries part of its own past forward. Temporal causal models make such dependencies explicit. A temporal causal model (TCM) is a structural causal model whose variables are time series~\citep{pearl2009causality, runge2023causal}. It is causal in the sense that each of its equations describes how a series is generated from its direct causes, so that an intervention on a cause propagates to its effects but not back to the cause~\citep{pearl2009causality}. Let $x_{i,t}$ denote the value of series $i$ at time step $t$. In a TCM, each value is a function of its direct causes and a noise term,
\begin{equation}
  x_{i,t} = f_i\bigl(\{\, x_{k,t-\ell} : (k,\ell) \in \mathrm{Pa}_i \,\},\ \varepsilon_{i,t}\bigr),
  \label{eq:tcm-node}
\end{equation}
where $f_i$ is the causal mechanism of series $i$ and the parent set $\mathrm{Pa}_i$ lists its causes as pairs of a series $k$ and a lag $\ell \ge 0$. Series $k$ acts on series $i$ with a delay of $\ell$ steps, and $\ell = 0$ means within the same step. A cause $(i,\ell)$ with $\ell \ge 1$ is the series' own past.

The causal links form a time series graph with one node per series and step~\citep{runge2023causal}. Edges never point backward in time and form no cycle within a step, so the graph is a directed acyclic graph (DAG), while series can still drive each other across lags. In the terminology of joint causal inference~\citep{mooij2020jci, gunther2023jpcmci}, this graph's exogenous nodes serve as context variables and its endogenous nodes as system variables. Exogenous nodes have no causes in the graph and can represent a trend, a seasonal cycle, or an abrupt level change. Endogenous nodes are computed from their causes by~\eqref{eq:tcm-node}.

Each draw of the graph and its functions yields one dataset, from which forecasting tasks are formed. One or more endogenous nodes become the targets. The other observable nodes, exogenous or endogenous, become covariates, either past-only, with only their history shown, or known-future, shown over the forecast horizon as well. A descendant of a target is never known-future, since its future would reveal the target's. Nodes that stay hidden act as latent drivers, which the model has to infer from what it sees. Because many hypotheses in the support of the prior can explain the same history, the posterior predictive distribution in Eq.~\eqref{eq:ppd} mixes their continuations, weighted by their posterior probabilities. Its spread therefore reflects both the noise under each hypothesis and the uncertainty about which one is true.

\subsection{Patching and attention in forecasting transformers}
\label{sec:background-architecture}

A forecasting transformer must represent both the order of observations and the point at which the forecast begins. Patching groups consecutive observations into a single token, preserving their order within the patch while shortening the token sequence processed by attention~\citep{nie2023patchtst,das2024timesfm}. In a decoder-only forecasting model, causal attention restricts the information available at each position to its own patch and those before it. TimesFM uses the representation of a visible patch to predict a block of future values~\citep{das2024timesfm}. Contiguous patch masking offers another way to train the decoder across forecast horizons. A run of masked patches following an observation provides prediction targets at increasing lead times from the same forecast origin~\citep{auer2025tirex}.

With several aligned series, the forecast origin can impose a different information boundary on each variable. Future target values are unknown, while a covariate such as a calendar indicator may be available throughout the horizon. Group attention, as used in Chronos-2, allows a target to draw on other series in the same forecasting task~\citep{ansari2025chronos2}.

\section{TimeH2O}
\label{sec:timeh2o}

\begin{figure}[!htbp]
  \centering
  \includegraphics{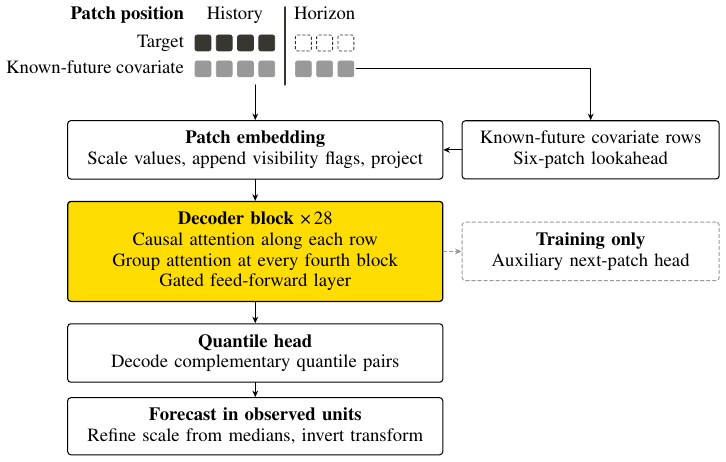}
  \caption{One decoder pass at a single patch size. Filled patches contain observations, and dashed outlines mark the target patches to forecast. The dashed branch predicts the next patch during training only.}
  \label{fig:timeh-architecture}
\end{figure}

Given the context $\mathcal D=(y_{1:C},X)$ of Section~\ref{sec:ppd}, \timeh estimates nine marginal quantiles, at levels $0.1,0.2,\ldots,0.9$, for each target and each of the next $H$ time steps. The same decoder reads a single target history, alone or with aligned known-future covariates. Its basic unit is a patch of consecutive values from one series. Attention along a row relates a patch to its history, while attention across rows lets the forecast depend on the covariates. Figure~\ref{fig:timeh-architecture} follows one forecast from the observed values to quantiles in the original units.

\FloatBarrier
\subsection{Causal scaling and patch embedding}
\label{sec:timeh-patches}

A row contains the history of one variable followed by positions for the forecast horizon. Target values in the horizon are masked. A known-future covariate may have observed values on both sides of the forecast origin. Each value has a binary visibility flag, so an observed zero, a missing observation, and a masked target can be handled without assigning a special number to missing values.

Two series can have the same shape and differ by orders of magnitude. To share weights across them, we adopt causal arcsinh scaling and a residual patch projection following Toto~2.0~\citep{khwaja2026toto2}. For patch $j$, let $\mu_j$ and $s_j$ be the mean and standard deviation of the visible observations through the end of that patch, with a positive floor on $s_j$. A visible value $v$ enters the network as
\begin{equation}
 z=\operatorname{arsinh}\!\left((v-\mu_j)/s_j\right).
 \label{eq:timeh-scale}
\end{equation}
The transform is approximately linear for small deviations from the running mean and compresses larger deviations logarithmically. We carry the last observed value across internal gaps and retain the visibility flags. A residual projection maps the resulting patch to one vector. Each token represents a patch of real-valued observations.

Patch size determines what the decoder can resolve. With a budget of 1024 history tokens, two observations per patch preserve fine detail over a short history, whereas sixteen cover 16384 observations. \timehv supports patch sizes $p\in\{2,4,8,16\}$ with one set of learned weights. Following the patch resizing principle of FlexiViT~\citep{beyer2023flexivit}, we obtain the input projections for shorter patches by mapping their sample positions onto the sixteen-step grid. At the output we resample in the opposite direction. All intermediate decoder blocks are shared across patch sizes.

\FloatBarrier
\subsection{Temporal and group attention}
\label{sec:timeh-decoder}

\timehv has 28 residual blocks, each with width 768, twelve attention heads, and a feed-forward width of 1536. Within a row, a patch can attend to earlier patches containing visible values and to itself. A masked horizon patch can therefore read the observed history directly, and its position determines how far into the future it must forecast. All horizon positions can be evaluated together. This is the inference counterpart of contiguous patch masking (CPM), which teaches a model to forecast across spans of masked patches~\citep{auer2025tirex,khwaja2026toto2}. We describe the training masks and auxiliary next-patch objective in Section~\ref{sec:training}.

\begin{figure}[!htbp]
  \centering
  \includegraphics{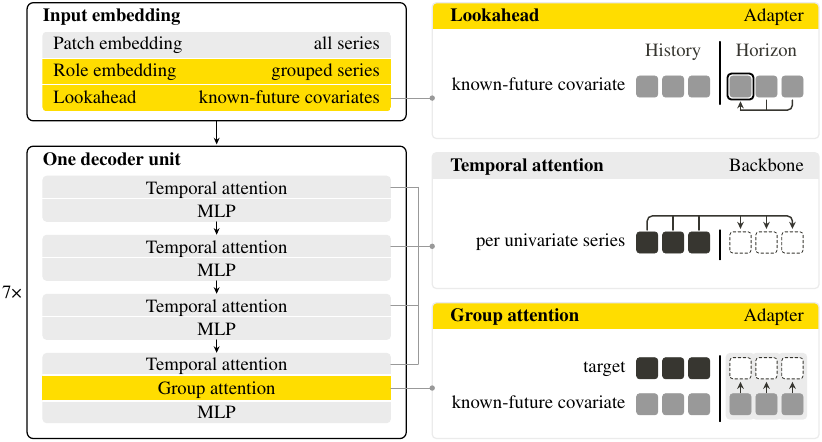}
  \caption{The univariate backbone (gray) and covariate adapter (yellow) of \timehv. The right panels show what the horizon patches read, omitting self-connections and other updates.}
  \label{fig:decoder}
\end{figure}

Every fourth block also attends across rows at the same patch position, following the group attention of Chronos-2~\citep{ansari2025chronos2}. A target can read another variable's history through its representation at the current position, but no series in another forecasting task can contribute. A learned embedding identifies the rows of known-future covariates. On such a row, a fully visible patch also receives a projection of the next six covariate patches, following the lookahead in TimesFM~3~\citep{timesfm3}. A target can therefore condition on an upcoming event while its own history still ends at the forecast origin. Future target values never enter this projection. The role embedding, lookahead projection, and group attention constitute the covariate adapter (Figure~\ref{fig:decoder}).

Each attention or feed-forward sublayer applies root mean square normalization (RMSNorm) before its residual update~\citep{zhang2019rmsnorm}. Temporal attention uses rotary position embeddings~\citep{su2024rope} and scales its dot products by the reciprocal of the head dimension, following the maximal-update parameterization ($\mu$P)~\citep{yang2022mup}. The feed-forward sublayer uses a gated linear unit with a SiLU gate (SwiGLU)~\citep{shazeer2020glu}. In addition to local residual paths, learned scalar skip connections link blocks in the first half of the stack to blocks in the second half in reverse order, in the manner of U-Net~\citep{ronneberger2015unet}. A final RMSNorm supplies the hidden states read by the quantile head.

\FloatBarrier
\subsection{Flip equivariance}
\label{sec:timeh-flip-equivariance}

Reflecting a series about any constant $a$ maps each value $v$ to $2a-v$. In Eq.~\eqref{eq:timeh-scale} the running mean becomes $2a-\mu_j$ while $s_j$ is unchanged, and since arsinh is odd, every scaled input $z$ becomes $-z$. Reflection therefore maps the vector $x$ of all scaled inputs to $-x$. We require the forecast to undergo the same reflection, which exchanges quantile levels $\tau$ and $1-\tau$. If $Q_\tau(x)$ denotes the decoder's forecast at level $\tau$ in scaled units for inputs $x$, then at each horizon step
\begin{equation}
 Q_\tau(-x)=-Q_{1-\tau}(x).
 \label{eq:timeh-flip}
\end{equation}
Inverting Eq.~\eqref{eq:timeh-scale} gives the corresponding relation in the original units for a series $y$ reflected about $a$, namely $\hat y_\tau(2a-y)=2a-\hat y_{1-\tau}(y)$.
For grouped inputs the sign change acts jointly on the numerical rows, leaving their roles and visibility flags fixed. TimesFM~2.5 can impose this relation by symmetric averaging~\citep{timesfm25}: it evaluates the model on both $x$ and $-x$, maps the second forecast back by negating it and reversing its quantile levels, and averages the two. The equivariant decoder satisfies Eq.~\eqref{eq:timeh-flip} in one forward pass at each patch size. The optional clipping and rounding of Section~\ref{sec:inference} are applied afterwards and are not equivariant.

We divide each hidden state into two equal parts. Under reflection its \emph{even} channels stay fixed and its \emph{odd} channels change sign. At the input, the even channels receive visibility flags and squared values, and the odd channels receive a linear projection of signed values. The attention projections preserve this split. For a query $q=(q_{\rm e},q_{\rm o})$ and key $k=(k_{\rm e},k_{\rm o})$, split into their even and odd channels, the dot product after reflection is
\[
  q_{\rm e}^{\top} k_{\rm e} + (-q_{\rm o})^{\top}(-k_{\rm o})
  = q_{\rm e}^{\top} k_{\rm e} + q_{\rm o}^{\top} k_{\rm o}
  = q^{\top}k.
\]
Rotary embeddings rotate channel pairs within each half, so the argument holds after the rotation as well. Attention therefore gives each value the same weight under reflection, even as its odd channels change sign. Similarly, the feed-forward gate reads even channels and squared odd channels, so multiplication by the gate preserves the parity of its input. Odd channels carry no biases. RMSNorm divides all channels by one root mean square, which reflection leaves unchanged because it squares each channel, and its learned gain, the residual and skip connections, and the per-channel query scale act channel-wise, so the split is preserved.

The quantile head predicts a midpoint $c_\tau$ from odd channels and a positive half-width $w_\tau$ from even channels for each complementary quantile pair. Its lower and upper outputs are $c_\tau-w_\tau$ and $c_\tau+w_\tau$, respectively. Reflection negates the midpoint and preserves the width, exchanging the two bounds as required. The median has its own odd projection. This construction also reduces the number of free parameters. For example, a parity-preserving $d$-by-$d$ attention projection has two blocks of size $d/2$ and hence $d^2/2$ learned weights. Counting all inference parameters at the released width and depth gives 108.8 million for \timehv and 183.2 million for the same configuration with unconstrained layers, a reduction of about 40\%.

\subsection{Quantile prediction and patch ensembling}
\label{sec:timeh-output}

The quantile head emits all $p$ steps of each horizon patch. We sort the nine outputs at each step and return them to the original units by inverting Eq.~\eqref{eq:timeh-scale}. Over a long horizon, the level and variability of the series may drift away from their estimates at the forecast origin. Following reversible instance normalization (RevIN)~\citep{kim2022revin} and its iterative refinement for CPM in TimesFM~3~\citep{timesfm3code}, we decode the median of the first masked patch, update the running mean and variance with those estimates, and use the updated mean and variance to decode the next patch. Only the scale calculation proceeds patch by patch. The transformer has already produced the normalized predictions for the entire horizon.

\emph{Patch ensembling} averages corresponding quantiles in the original units~\citep{lichtendahl2013quantiles}. Let $C\le 16384$ be the retained history length and $\hat y^{(p)}_{C+h,\tau}$ the forecast at lead time $h$ and quantile level $\tau$ from patch size $p$. The eligible patch sizes and ensemble forecast are
\begin{equation}
  \mathcal P_C = \bigl\{p\in\{2,4,8,16\} : \lceil C/p\rceil \le 1024\bigr\},
  \qquad
  \hat y_{C+h,\tau} = \frac{1}{|\mathcal P_C|}\sum_{p\in\mathcal P_C}\hat y^{(p)}_{C+h,\tau}.
  \label{eq:timeh-ensemble}
\end{equation}

\subsection{Backbone and covariate priors}
\label{sec:prior}
The decoder specifies what information a forecast can use. What that information reveals about the future depends on the prior, the distribution over hypotheses according to which the training data are drawn (Section~\ref{sec:ppd}). Each prior has a TCM component, a distribution over the temporal causal models of Section~\ref{sec:tcm}. Real series often show saturation, thresholds, seasonality whose amplitude follows the level, or effects that occur only when several causes coincide. We therefore draw each causal mechanism $f_i$ at random from linear and nonlinear functions of its causes, so that causes can interact, possibly at different lags.

\begin{figure}[!htbp]
  \centering
  \includegraphics[width=\linewidth]{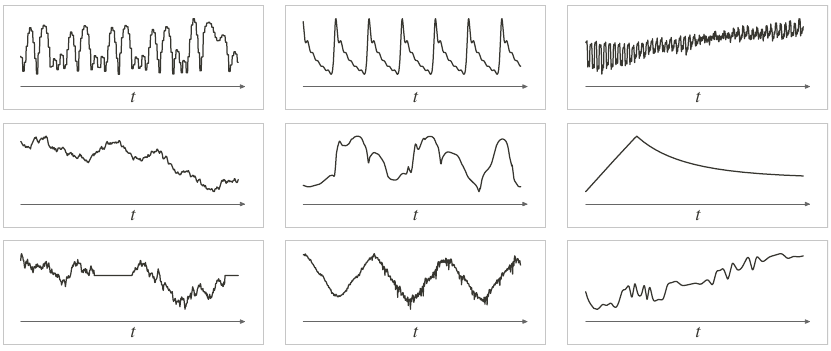}
  \caption{Nine selected series generated by temporal causal models drawn from the backbone prior. The examples show recurring patterns, changes in level and slope, and irregular fluctuations.}
  \label{fig:tcm}
\end{figure}

\timeh is trained in two stages, each with its own prior. The backbone prior mixes a distribution over temporal causal models, which compose simple processes such as trends, cycles, and noise into structured time series (Figure~\ref{fig:tcm}), with the empirical distribution of a public corpus of real-world time series (Appendix~\ref{app:real-corpus}). Tasks built from the backbone prior show only the target, without covariates.

The covariate prior of the second stage is again a mixture of a TCM component and a component built on real series, but each of its tasks pairs one target with a set of known-future covariates, whose values are also shown over the forecast horizon. In most tasks, a TCM generates the target, and some of its exogenous nodes are shown as known-future covariates. In the remaining tasks, a real series becomes the target and receives generated covariates that act on it, following the informative covariate augmentation (ICA) of COSMIC~\citep{auer2025cosmic}. Covariates in practice are not always informative. Some tasks therefore include covariates that have no effect on the target, and many show known-future covariates as forecasts with an error of their own, while the target responds to the true values. Whether and how strongly a covariate drives the target is thus unknown, and the network has to infer it from the context rather than assume it.

\FloatBarrier

\section{Training}
\label{sec:training}

Each training window covers a contiguous interval of a target series drawn from the prior of the current training stage (Section~\ref{sec:prior}). Backbone windows are univariate, while adapter windows add known-future covariates aligned with the target. In both stages, we apply contiguous patch masking (CPM; Section~\ref{sec:training-masks}), withholding the final forecast horizon and spans within the history, so that one window yields forecasts at several origins.

\subsection{Contiguous patch masking}
\label{sec:training-masks}

In CPM, spans of consecutive observations are withheld from the decoder and used as prediction targets~\citep{auer2025tirex,khwaja2026toto2}. Besides the target horizon at the end of each window, we mask spans within the history. Different masks can therefore produce several partially observed histories from the same fully observed series. A recent seasonal cycle, for example, may be visible under one mask and partly masked by another. Resampling the mask acts as a form of input regularization because the forecasting objective rewards patterns that remain informative across different subsets of the observed history.

Each interior gap also supplies a forecast origin. From the last visible target patch before the gap, successive masked patches correspond to progressively longer lead times. Under causal attention, the forecasts inside a gap cannot read the target patches that follow it. When observations resume, they become context for forecasts at later origins in the same window. A single pass through the decoder therefore contributes forecast errors to the loss at several origins and lead times. Only withheld values for which an observation exists supply a target.

\subsection{Sequence packing and next-patch prediction}
\label{sec:training-packing}

Sequence packing places the tokens of several training windows in a single fixed-length sequence. Since windows vary in length, packing reduces the padding needed for short windows. Each window remains a separate forecasting problem. Attention stays within its boundaries, patch positions restart at its first token, and each series retains its own scaling statistics.

During backbone training, an auxiliary next-patch head reads the representation of each eligible visible patch and predicts the same nine quantiles for the following patch. We compute the loss on observed values in the next patch, even when that patch is visible to later positions. We scale those values using the mean and standard deviation of the patch making the prediction. We skip next-patch pairs that cross a window boundary. Thus a visible patch can supply both context for the quantile head's forecasts and supervision for the preceding patch. The next-patch head is discarded after backbone training.

\begin{figure}[!htbp]
  \centering
  \includegraphics{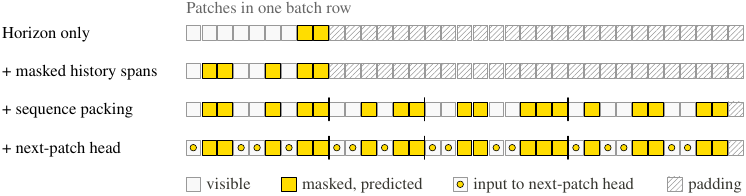}
  \caption{Masked history spans, sequence packing, and next-patch prediction are added in turn. Vertical lines mark window boundaries.}
  \label{fig:training-signal}
\end{figure}

Interior masking creates additional targets within a window, packing places more windows in each batch, and the next-patch head extends supervision to visible patches (Figure~\ref{fig:training-signal}). A value can contribute to both objectives when the quantile head predicts it inside a gap and the next-patch head predicts it from the preceding patch.

\subsection{Quantile loss and spread weighting}
\label{sec:training-loss}

For a withheld value $z_t$ in the scaled coordinates of Eq.~\eqref{eq:timeh-scale}, let $u_{t,\tau}=z_t-\hat z_{t,\tau}$ be the error at quantile level $\tau$. We use the pinball loss $\rho_\tau(u)=u(\tau-\mathbf{1}_{u<0})$~\citep{koenker1978quantile}. At each position we average $2\rho_\tau(u_{t,\tau})$ over the nine predicted quantile levels.

In both training stages of \timehv, the quantile head gives less weight to positions with wider predicted intervals. Let $\mathcal B$ be the set of withheld target positions with observed values in a batch. At position $t\in\mathcal B$, the floored width $\Delta_t$ of the predicted 10th--90th percentile interval in scaled coordinates and its relative weight $w_t$ are
\begin{equation}
  \Delta_t = \max\!\left\{\hat z_{t,0.9}-\hat z_{t,0.1},\,10^{-3}\right\},
  \qquad
  w_t = \frac{|\mathcal B|\,\Delta_t^{-1/4}}{\sum_{s\in\mathcal B}\Delta_s^{-1/4}}.
  \label{eq:spread-weight}
\end{equation}
The weights have mean one over $\mathcal B$. When two intervals are above the floor, a position with an interval sixteen times as wide receives half the weight of the other. We multiply each position's loss by $w_t$ before averaging and hold $w_t$ fixed during differentiation. The next-patch head averages its losses with equal weight per observed value.

\subsection{Backbone and adapter optimization}
\label{sec:training-stages}

\begin{figure}[!htbp]
  \centering
  \includegraphics[width=\linewidth]{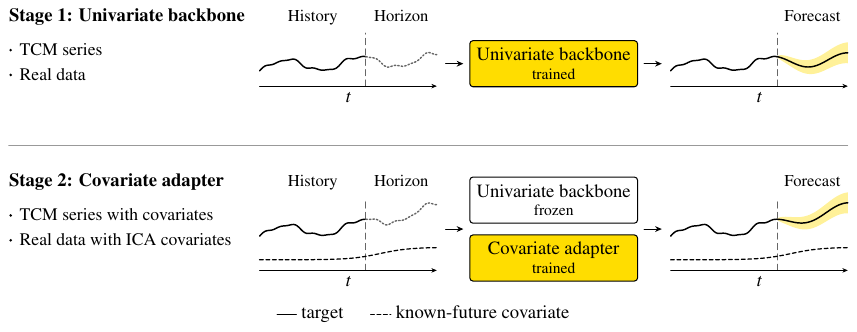}
  \caption{Two-stage training of \timehv. Stage 1 trains the univariate backbone on target histories. Stage 2 keeps the backbone fixed and trains the adapter to use known-future covariates. TCM and ICA denote temporal causal model and informative covariate augmentation, respectively.}
  \label{fig:stages}
\end{figure}

Let $\mathcal L_{\rm mask}$ denote the spread-weighted loss on withheld values and $\mathcal L_{\rm next}$ the auxiliary next-patch loss. We train the univariate backbone to minimize $\mathcal L_{\rm mask}+\mathcal L_{\rm next}$ with group attention disabled. We then freeze the backbone and train the adapter to minimize $\mathcal L_{\rm mask}$ on the target series of tasks built from the covariate prior (Section~\ref{sec:prior}, Figure~\ref{fig:stages}). The updates affect the role embedding, the lookahead projection, and the group attention layers. The forecast from the target history alone therefore stays the same. Both stages use NorMuon~\citep{li2025normuon} alongside AdamW, with linear warmup followed by cosine decay.

\FloatBarrier
\section{Inference}
\label{sec:inference}

We provide \timehv through \texttt{h2ofm}, our open-source Python package for inference.\footnote{\url{https://pypi.org/project/h2ofm/}} We release the weights for \timehv\footnote{\url{https://huggingface.co/h2oai/timeh2o-v1}} and TimeH2O-v1-tiny\footnote{\url{https://huggingface.co/h2oai/timeh2o-v1-tiny}} under the H2O Model Non-Commercial Licence v1.0. TimeH2O-v1-tiny is a univariate model variant with 5.8 million parameters and a single patch size of 8.

For a single target, \timehv takes the observed history as one input row. Each known-future covariate occupies a separate row aligned with the target, holding its historical and future values. \timehv ignores past-only covariates. Given a target history and a forecast horizon, the \texttt{forecast} method returns nine quantiles for each future time step, with the median as the point forecast. In multi-target tasks, the model forecasts each target separately using its own history and any known-future covariates.

\begin{figure}[!htbp]
  \centering
  \includegraphics[width=\linewidth]{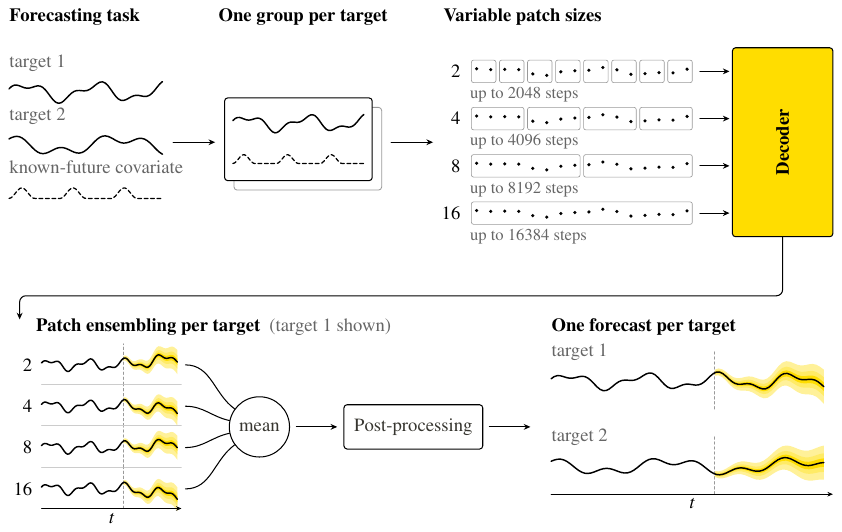}
  \caption{Inference with \timehv. The two targets share a known-future covariate and are forecast separately. Patch ensembling, illustrated for target~1, averages corresponding quantiles across patch sizes at each forecast step.}
  \label{fig:inference}
\end{figure}

With patch ensembling enabled, each eligible patch size forecasts the full horizon. At $\tau=0.5$, Eq.~\eqref{eq:timeh-ensemble} gives the point forecast as the average of the medians. The \texttt{h2ofm} package also provides two optional post-processing steps. If all observed target values are nonnegative, clipping keeps the forecasts nonnegative as well. For targets with integer-valued histories, forecasts can be rounded to the nearest integer. We used both options for our submissions to the official fev-bench and GIFT-Eval leaderboards. Figure~\ref{fig:inference} summarizes these steps.

\FloatBarrier
\section{Results}
\label{sec:results}

We evaluate \timehv zero-shot on the 100 forecasting tasks of fev-bench~\citep{shchur2025fevbench} and the 97 tasks of GIFT-Eval~\citep{aksu2024gifteval}. Both benchmarks span a wide range of domains, including energy, transportation, weather, retail, and healthcare. They compare forecasts with the Seasonal Naive baseline, which repeats the observations from the most recent season.

\subsection{Zero-shot benchmarks}

The fev-bench tasks vary in the number of targets and in which covariates are available at the forecast origin~\citep{shchur2025fevbench}. Of the 65 single-target tasks, 28 provide only the target history and four also provide static covariates. The remaining 33 include dynamic covariates, such as a weather forecast or a calendar indicator. In 28 of these tasks, at least one covariate is known-future. The other five supply only past values of their dynamic covariates. The 35 multi-target tasks require forecasts for several series and may also supply covariates.

GIFT-Eval also includes both single-target and multi-target forecasting tasks~\citep{aksu2024gifteval}. Each of its 97 tasks is a dataset, frequency, and horizon configuration, and 43 have multiple targets. Some configurations supply past-only covariates, but none supply known-future covariates, so \timehv uses each target's history alone. Forecast horizons span 480 or 600 time steps in the medium-horizon configurations and 720 or 900 in the long-horizon configurations.

For each of the $T$ fev-bench tasks, let $r_i$ denote the model's scaled quantile loss divided by that of Seasonal Naive on task $i$. The skill score, expressed as a percentage, is~\citep[Eq.~(4)]{shchur2025fevbench}
\[
  100\left[1 - \exp\!\left(\frac{1}{T}\sum_{i=1}^{T}
  \log\!\left(\operatorname{clip}(r_i, 0.01, 100)\right)\right)\right].
\]
The win rate measures how often a model achieves a lower loss than another submission on the same task, with ties receiving half credit. GIFT-Eval evaluates the median forecast using mean absolute scaled error (MASE) and the quantile forecasts using an approximation to the continuous ranked probability score (CRPS). For each metric, the reported score is the geometric mean across configurations of the model's error relative to Seasonal Naive.

\begin{table}[htbp]
\centering
\caption{Selected results from the 23 October 2026 fev-bench~\citep{fev2026snapshot} and GIFT-Eval~\citep{gift2026snapshot} leaderboards.}
\label{tab:benchmark-results}
\small
\begin{threeparttable}
\newcommand{\metricheading}[1]{\makebox[6.2em][r]{#1}}
\begin{tabular}{@{}l*{4}{r}}
\toprule
 & \multicolumn{2}{c}{fev-bench} & \multicolumn{2}{c}{GIFT-Eval} \\
\cmidrule(lr){2-3}\cmidrule(lr){4-5}
Model & \metricheading{Win rate (\%) $\uparrow$} & \metricheading{Skill (\%) $\uparrow$}
      & \metricheading{CRPS $\downarrow$} & \metricheading{MASE $\downarrow$} \\
\midrule
\timehv & \textbf{91.9} & \textbf{50.8} & \textbf{0.441} & \textbf{0.654} \\
Timestral-209M & 89.6 & 50.4 & 0.446 & 0.658 \\
t0-gamma~\citep{tfc2026t0gamma} & 88.1 & 49.4 & 0.452 & 0.661 \\
TimesFM-3 & 82.7 & 49.0 & 0.456 & 0.667 \\
Chronos-2 & 76.8 & 47.3 & 0.485 & 0.698 \\
t0-beta~\citep{meyer2026t0} & 74.5 & 46.7 & 0.474 & 0.687 \\
Toto-2.0-2.5B & 73.0 & 44.4 & 0.476 & 0.696 \\
\midrule
TimeH2O-v1-tiny\textsuperscript{a} & 75.1 & 45.5 & 0.468 & 0.687 \\
\bottomrule
\end{tabular}
\par\vspace{2pt}
{\footnotesize\raggedright\textsuperscript{a} No longer shown on the official fev-bench leaderboard, which now lists \timehv instead.\par}
\end{threeparttable}
\end{table}

\timehv leads the comparison on both the win rate and the skill score on fev-bench (Table~\ref{tab:benchmark-results}). On GIFT-Eval it has the lowest aggregate error among zero-shot foundation models for both the median and the quantile forecasts. The difference in CRPS from Timestral-209M varies with the forecast horizon. The two models are close on the 55 short-horizon configurations (0.464 for \timehv and 0.465 for Timestral-209M). The gap is wider on the 21 medium-horizon configurations (0.409 and 0.421) and the 21 long-horizon configurations (0.414 and 0.423).

On the 35 fev-bench tasks with multiple targets, \timehv forecasts each target separately and reaches 58.0\% skill, compared with 58.3\% for Timestral-209M. On the 33 single-target tasks with dynamic covariates, \timehv reaches 52.1\% skill, compared with 51.3\% for Timestral-209M and 49.4\% for TimesFM-3.

\FloatBarrier
\subsection{Model size and ablations}

We compare the zero-shot forecasting accuracy of \timehv and its smaller univariate variant, TimeH2O-v1-tiny, on both benchmarks (Table~\ref{tab:benchmark-results}). The 5.8-million-parameter model reaches 45.5\% skill on fev-bench, compared with 50.8\% for the full model with 108.8 million parameters. On GIFT-Eval, the tiny model achieves a relative CRPS of 0.468 and a relative MASE of 0.687, compared with 0.441 and 0.654 for the full model.\footnote{See Figure~\ref{fig:efficiency} in Appendix~\ref{app:model-size} for the Pareto front in terms of fev-bench skill and parameter count.}

To examine the contribution of real training data, we train a variant of the full model using only synthetic series generated from the prior over temporal causal models (Table~\ref{tab:ablations}). This variant reaches 49.79\% skill on fev-bench, within 1.04 percentage points of the 50.83\% achieved with the full training mixture. Adding real data also improves both probabilistic and point forecasts on GIFT-Eval, lowering relative CRPS from 0.459 to 0.441 and relative MASE from 0.676 to 0.654.

\begin{table}[!htbp]
\centering
\caption{Ablations on fev-bench and GIFT-Eval. The first row gives the official submission. All three settings use the same post-processing, clipping forecasts at zero for targets with nonnegative histories and rounding them to the nearest integer for targets with integer-valued histories.}
\label{tab:ablations}
\small
\newcommand{\giftnote}{\rlap{\kern0.5pt\textsuperscript{a}}}
\begin{tabular}{@{}lrrr}
\toprule
 & fev-bench & \multicolumn{2}{c}{GIFT-Eval} \\
\cmidrule(lr){2-2}\cmidrule(l){3-4}
Setting & Skill (\%) $\uparrow$ & CRPS $\downarrow$ & MASE $\downarrow$ \\
\midrule
\timehv (release) & 50.83 & 0.441 & 0.654 \\
Without known-future covariates & 47.84 & 0.441\giftnote & 0.654\giftnote \\
Synthetic-only training & 49.79 & 0.459 & 0.676 \\
\bottomrule
\addlinespace[2pt]
\multicolumn{4}{@{}l@{}}{\footnotesize\textsuperscript{a} GIFT-Eval has no tasks with known-future covariates.} \\
\end{tabular}
\end{table}
\FloatBarrier

\begin{figure}[!htbp]
  \centering
  \includegraphics[width=\linewidth]{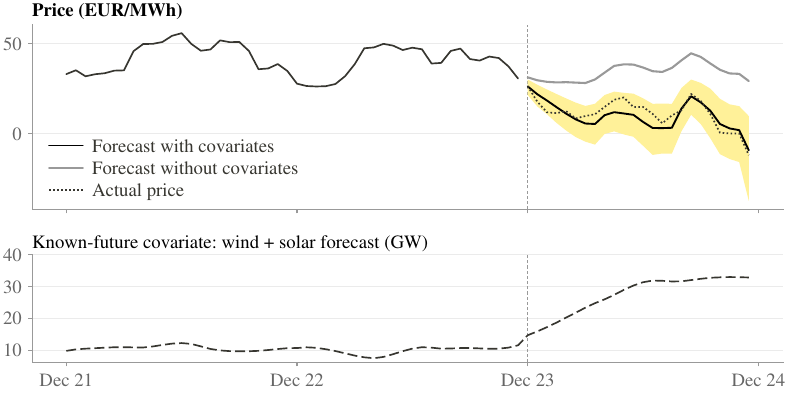}
  \caption{German day-ahead electricity prices (fev-bench, \texttt{epf\_de}). Lines show \timehv median forecasts with and without covariates. Shading marks the 80\% prediction interval with covariates.}
  \label{fig:covariate-example}
\end{figure}

With the same frozen backbone, using known-future covariates raises fev-bench skill from 47.84\% to 50.83\% overall and from 44.7\% to 54.7\% on the 28 single-target tasks with such covariates. Loss falls on 24 of those 28 tasks. For German day-ahead electricity prices (Figure~\ref{fig:covariate-example}), the forecast from price history alone is nearly flat, while the forecast with covariates follows the observed decline.

\FloatBarrier
\section{Conclusion}
\label{sec:conclusion}

As of October 2026, \timehv ranks first on the official fev-bench leaderboard, with a skill score of 50.83\% and a win rate of 91.9\%. It also achieves the lowest relative MASE and CRPS in the GIFT-Eval comparison in Table~\ref{tab:benchmark-results}.

As for the question raised in the introduction, a model trained on synthetic data alone forecasts real-world data almost as well as the top-scoring models on fev-bench and GIFT-Eval. Temporal causal models sampled from the prior generate series with patterns such as seasonal cycles whose amplitude changes, trends that flatten, and shifts in level. A variant trained exclusively on these synthetic series reaches 49.79\% skill on fev-bench, about one percentage point behind \timehv. On GIFT-Eval, its relative CRPS is 0.459, compared with 0.441 for \timehv. Its accuracy on both benchmarks is comparable to TimesFM-3 and above Chronos-2, two models trained on mixtures of real and synthetic data. Most of what is needed to forecast real series can thus be learned from a prior over temporal causal models, while real series add a smaller refinement.

In a separate retrospective study of the Walmart store sales forecasting competition~\citep{walmart2014storesales}, fine-tuning \timehv on historical sales reduces weighted mean absolute error by 9.1\% relative to the zero-shot forecast. Both forecasts use sales history alone~\citep{mueller2026walmart}. As zero-shot accuracy improves, an open question is whether the gain from fine-tuning on the same task diminishes and which tasks continue to benefit from adaptation.

With just 5.8 million parameters, TimeH2O-v1-tiny reaches 45.5\% skill on fev-bench using only the target history, in patches of eight observations. On both benchmarks, it outperforms Toto-2.0-2.5B, a model with 2.5 billion parameters~\citep{khwaja2026toto2}. Flip equivariance, which \timehv and TimeH2O-v1-tiny both use, reduces the parameter count of each by about 40\% relative to an unconstrained decoder of the same configuration (Section~\ref{sec:timeh-flip-equivariance}). How much the prior and the architecture each contribute to the accuracy remains open, since our ablations do not separate them. Because synthetic series can be generated for any structure a temporal causal model can express, extending the prior to richer forecasting settings is a natural next step.

\bibliographystyle{plainnat}
\bibliography{references}

\begin{thebibliography}{52}
\providecommand{\natexlab}[1]{#1}
\providecommand{\url}[1]{\texttt{#1}}
\expandafter\ifx\csname urlstyle\endcsname\relax
  \providecommand{\doi}[1]{doi: #1}\else
  \providecommand{\doi}{doi: \begingroup \urlstyle{rm}\Url}\fi

\bibitem[Aksu et~al.(2024)Aksu, Woo, Liu, et~al.]{aksu2024gifteval}
Taha Aksu, Gerald Woo, Juncheng Liu, et~al.
\newblock {GIFT-Eval}: A benchmark for general time series forecasting model
  evaluation.
\newblock \emph{arXiv preprint arXiv:2410.10393}, 2024.

\bibitem[Ansari et~al.(2024)Ansari, Stella, Turkmen, Zhang, Mercado, Shen,
  Shchur, Rangapuram, Pineda~Arango, Kapoor, et~al.]{ansari2024chronos}
Abdul~Fatir Ansari, Lorenzo Stella, Caner Turkmen, Xiyuan Zhang, Pedro Mercado,
  Huibin Shen, Oleksandr Shchur, Syama~Sundar Rangapuram, Sebastian
  Pineda~Arango, Shubham Kapoor, et~al.
\newblock Chronos: Learning the language of time series.
\newblock \emph{Transactions on Machine Learning Research}, 2024.
\newblock arXiv:2403.07815.

\bibitem[Ansari et~al.(2025)Ansari, Shchur, K{\"u}ken,
  et~al.]{ansari2025chronos2}
Abdul~Fatir Ansari, Oleksandr Shchur, Jaris K{\"u}ken, et~al.
\newblock Chronos-2: From univariate to universal forecasting.
\newblock \emph{arXiv preprint arXiv:2510.15821}, 2025.

\bibitem[Auer et~al.(2025{\natexlab{a}})Auer, Parthipan, Mercado, Ansari,
  Stella, Wang, Bohlke-Schneider, and Rangapuram]{auer2025cosmic}
Andreas Auer, Raghul Parthipan, Pedro Mercado, Abdul~Fatir Ansari, Lorenzo
  Stella, Bernie Wang, Michael Bohlke-Schneider, and Syama~Sundar Rangapuram.
\newblock Zero-shot time series forecasting with covariates via in-context
  learning.
\newblock \emph{arXiv preprint arXiv:2506.03128}, 2025{\natexlab{a}}.

\bibitem[Auer et~al.(2025{\natexlab{b}})Auer, Podest, Klotz, B{\"o}ck,
  Klambauer, and Hochreiter]{auer2025tirex}
Andreas Auer, Patrick Podest, Daniel Klotz, Sebastian B{\"o}ck, G{\"u}nter
  Klambauer, and Sepp Hochreiter.
\newblock {TiRex}: Zero-shot forecasting across long and short horizons with
  enhanced in-context learning.
\newblock In \emph{Advances in Neural Information Processing Systems},
  volume~38, 2025{\natexlab{b}}.
\newblock \doi{10.52202/085713-1929}.

\bibitem[{AutoGluon}(2026)]{fev2026snapshot}
{AutoGluon}.
\newblock {fev-bench} leaderboard results, 23 october 2026.
\newblock \url{https://github.com/autogluon/fev/tree/ceb25ae}, 2026.

\bibitem[Balestra and Nerlove(1966)]{balestra1966pooling}
Pietro Balestra and Marc Nerlove.
\newblock Pooling cross section and time series data in the estimation of a
  dynamic model: The demand for natural gas.
\newblock \emph{Econometrica}, 34\penalty0 (3):\penalty0 585--612, 1966.
\newblock \doi{10.2307/1909771}.

\bibitem[Beyer et~al.(2023)Beyer, Izmailov, Kolesnikov, Caron, Kornblith, Zhai,
  Minderer, Tschannen, Alabdulmohsin, and Pavetic]{beyer2023flexivit}
Lucas Beyer, Pavel Izmailov, Alexander Kolesnikov, Mathilde Caron, Simon
  Kornblith, Xiaohua Zhai, Matthias Minderer, Michael Tschannen, Ibrahim
  Alabdulmohsin, and Filip Pavetic.
\newblock {FlexiViT}: One model for all patch sizes.
\newblock In \emph{Proceedings of the IEEE/CVF Conference on Computer Vision
  and Pattern Recognition (CVPR)}, pages 14496--14506, 2023.

\bibitem[Bishop(2006)]{bishop2006pattern}
Christopher~M. Bishop.
\newblock \emph{Pattern Recognition and Machine Learning}.
\newblock Springer, New York, 2006.

\bibitem[Box and Jenkins(1968)]{box1968forecasting}
George E.~P. Box and Gwilym~M. Jenkins.
\newblock Some recent advances in forecasting and control.
\newblock \emph{Journal of the Royal Statistical Society: Series C (Applied
  Statistics)}, 17\penalty0 (2):\penalty0 91--109, 1968.
\newblock \doi{10.2307/2985674}.

\bibitem[Cohen et~al.(2025)Cohen, Khwaja, Doubli, et~al.]{cohen2025toto}
Ben Cohen, Emaad Khwaja, Youssef Doubli, et~al.
\newblock This time is different: An observability perspective on time series
  foundation models.
\newblock \emph{arXiv preprint arXiv:2505.14766}, 2025.

\bibitem[Das et~al.(2024)Das, Kong, Sen, and Zhou]{das2024timesfm}
Abhimanyu Das, Weihao Kong, Rajat Sen, and Yichen Zhou.
\newblock A decoder-only foundation model for time-series forecasting.
\newblock In \emph{International Conference on Machine Learning}, 2024.
\newblock arXiv:2310.10688.

\bibitem[Dooley et~al.(2023)Dooley, Khurana, Mohapatra, Naidu, and
  White]{dooley2023forecastpfn}
Samuel Dooley, Gurnoor~Singh Khurana, Chirag Mohapatra, Siddartha Naidu, and
  Colin White.
\newblock {ForecastPFN}: Synthetically-trained zero-shot forecasting.
\newblock In \emph{Advances in Neural Information Processing Systems}, 2023.
\newblock arXiv:2311.01933.

\bibitem[Garg et~al.(2025)Garg, Ali, Hollmann, Purucker, M{\"u}ller, and
  Hutter]{garg2025realtabpfn}
Anurag Garg, Muhammad Ali, Noah Hollmann, Lennart Purucker, Samuel M{\"u}ller,
  and Frank Hutter.
\newblock {Real-TabPFN}: Improving tabular foundation models via continued
  pre-training with real-world data.
\newblock \emph{arXiv preprint arXiv:2507.03971}, 2025.

\bibitem[Gneiting(2011)]{gneiting2011making}
Tilmann Gneiting.
\newblock Making and evaluating point forecasts.
\newblock \emph{Journal of the American Statistical Association}, 106\penalty0
  (494):\penalty0 746--762, 2011.

\bibitem[{Google Research}(2025)]{timesfm25}
{Google Research}.
\newblock {TimesFM} 2.5.
\newblock Model card,
  \url{https://huggingface.co/google/timesfm-2.5-200m-pytorch}, 2025.

\bibitem[{Google Research}(2026{\natexlab{a}})]{timesfm3}
{Google Research}.
\newblock {TimesFM} 3.0.
\newblock Model card, \url{https://huggingface.co/google/timesfm-3.0-pytorch},
  2026{\natexlab{a}}.

\bibitem[{Google Research}(2026{\natexlab{b}})]{timesfm3code}
{Google Research}.
\newblock {TimesFM} 3.0.0.
\newblock Python package, \url{https://pypi.org/project/timesfm/3.0.0/},
  2026{\natexlab{b}}.

\bibitem[G{\"u}nther et~al.(2023)G{\"u}nther, Ninad, and
  Runge]{gunther2023jpcmci}
Wiebke G{\"u}nther, Urmi Ninad, and Jakob Runge.
\newblock Causal discovery for time series from multiple datasets with latent
  contexts.
\newblock In \emph{Proceedings of the Thirty-Ninth Conference on Uncertainty in
  Artificial Intelligence}, volume 216 of \emph{Proceedings of Machine Learning
  Research}, pages 766--776, 2023.

\bibitem[{H2O.ai}(2026)]{h2o2026timeh2ocard}
{H2O.ai}.
\newblock {TimeH2O-v1} model card.
\newblock \url{https://huggingface.co/h2oai/timeh2o-v1}, 2026.

\bibitem[Hollmann et~al.(2023)Hollmann, M{\"u}ller, Eggensperger, and
  Hutter]{hollmann2023tabpfn}
Noah Hollmann, Samuel M{\"u}ller, Katharina Eggensperger, and Frank Hutter.
\newblock {TabPFN}: A transformer that solves small tabular classification
  problems in a second.
\newblock In \emph{International Conference on Learning Representations
  (ICLR)}, 2023.

\bibitem[Hollmann et~al.(2025)Hollmann, M{\"u}ller, Purucker, Krishnakumar,
  K{\"o}rfer, Hoo, Schirrmeister, and Hutter]{hollmann2025tabpfn}
Noah Hollmann, Samuel M{\"u}ller, Lennart Purucker, Arjun Krishnakumar, Max
  K{\"o}rfer, Shi~Bin Hoo, Robin~Tibor Schirrmeister, and Frank Hutter.
\newblock Accurate predictions on small data with a tabular foundation model.
\newblock \emph{Nature}, 2025.
\newblock \doi{10.1038/s41586-024-08328-6}.

\bibitem[Hoo et~al.(2025)Hoo, M{\"u}ller, Salinas, et~al.]{hoo2025tabpfnts}
Shi~Bin Hoo, Samuel M{\"u}ller, David Salinas, et~al.
\newblock From tables to time: Extending {TabPFN-v2} to time series
  forecasting.
\newblock \emph{arXiv preprint arXiv:2501.02945}, 2025.

\bibitem[Khwaja et~al.(2026)Khwaja, Lettieri, Woo, et~al.]{khwaja2026toto2}
Emaad Khwaja, Chris Lettieri, Gerald Woo, et~al.
\newblock Toto 2.0: Time series forecasting enters the scaling era.
\newblock \emph{arXiv preprint arXiv:2605.20119}, 2026.

\bibitem[Kim et~al.(2022)Kim, Kim, Tae, Park, Choi, and Choo]{kim2022revin}
Taesung Kim, Jinhee Kim, Yunwon Tae, Cheonbok Park, Jang-Ho Choi, and Jaegul
  Choo.
\newblock Reversible instance normalization for accurate time-series
  forecasting against distribution shift.
\newblock In \emph{International Conference on Learning Representations}, 2022.
\newblock URL \url{https://openreview.net/forum?id=cGDAkQo1C0p}.

\bibitem[Kleijn and van~der Vaart(2012)]{kleijn2012bernstein}
B.~J.~K. Kleijn and A.~W. van~der Vaart.
\newblock The {Bernstein-Von-Mises} theorem under misspecification.
\newblock \emph{Electronic Journal of Statistics}, 6:\penalty0 354--381, 2012.
\newblock \doi{10.1214/12-EJS675}.

\bibitem[Koenker and Bassett(1978)]{koenker1978quantile}
Roger Koenker and Gilbert Bassett, Jr.
\newblock Regression quantiles.
\newblock \emph{Econometrica}, 46\penalty0 (1):\penalty0 33--50, 1978.

\bibitem[Li et~al.(2025)Li, Liu, Liang, et~al.]{li2025normuon}
Zichong Li, Liming Liu, Chen Liang, et~al.
\newblock {NorMuon}: Making {Muon} more efficient and scalable.
\newblock \emph{arXiv preprint arXiv:2510.05491}, 2025.

\bibitem[Lichtendahl et~al.(2013)Lichtendahl, Grushka-Cockayne, and
  Winkler]{lichtendahl2013quantiles}
Kenneth~C. Lichtendahl, Jr., Yael Grushka-Cockayne, and Robert~L. Winkler.
\newblock Is it better to average probabilities or quantiles?
\newblock \emph{Management Science}, 59\penalty0 (7):\penalty0 1594--1611,
  2013.

\bibitem[Meyer et~al.(2026)Meyer, Sole, Xiang, et~al.]{meyer2026t0}
Lucas Meyer, Claudio Sole, Huikan Xiang, et~al.
\newblock $t_0$: A time-series foundation model for forecasting with context.
\newblock \emph{arXiv preprint arXiv:2609.24559}, 2026.

\bibitem[Mitchell(1997)]{mitchell1997machine}
Tom~M. Mitchell.
\newblock \emph{Machine Learning}.
\newblock McGraw-Hill, New York, 1997.

\bibitem[Mooij et~al.(2020)Mooij, Magliacane, and Claassen]{mooij2020jci}
Joris~M. Mooij, Sara Magliacane, and Tom Claassen.
\newblock Joint causal inference from multiple contexts.
\newblock \emph{Journal of Machine Learning Research}, 21\penalty0
  (99):\penalty0 1--108, 2020.

\bibitem[M{\"u}ller and Michailidis(2026)]{mueller2026walmart}
Mathias M{\"u}ller and Marios Michailidis.
\newblock From first place on {fev-bench} to the top of a {Kaggle} classic:
  {TimeH2O-v1} on {Walmart} store sales.
\newblock {H2O.ai} blog, \url{https://h2o.ai/blog/2026/timeh2o-walmart}, 2026.

\bibitem[M{\"u}ller et~al.(2022)M{\"u}ller, Hollmann, Pineda~Arango, Grabocka,
  and Hutter]{mueller2022pfn}
Samuel M{\"u}ller, Noah Hollmann, Sebastian Pineda~Arango, Josif Grabocka, and
  Frank Hutter.
\newblock Transformers can do bayesian inference.
\newblock In \emph{International Conference on Learning Representations}, 2022.

\bibitem[Nie et~al.(2023)Nie, Nguyen, Sinthong, and
  Kalagnanam]{nie2023patchtst}
Yuqi Nie, Nam~H. Nguyen, Phanwadee Sinthong, and Jayant Kalagnanam.
\newblock A time series is worth 64 words: Long-term forecasting with
  transformers.
\newblock In \emph{International Conference on Learning Representations}, 2023.
\newblock arXiv:2211.14730.

\bibitem[Pearl(2009)]{pearl2009causality}
Judea Pearl.
\newblock \emph{Causality: Models, Reasoning, and Inference}.
\newblock Cambridge University Press, 2 edition, 2009.

\bibitem[Petralia et~al.(2026)]{timestral}
Adrien Petralia et~al.
\newblock {Timestral}.
\newblock \emph{arXiv preprint arXiv:2610.37585}, 2026.

\bibitem[Qiao et~al.(2026)]{qiao2026time}
Z.~Qiao et~al.
\newblock It's {TIME}: Towards the next generation of time series forecasting
  benchmarks.
\newblock In \emph{International Conference on Machine Learning (ICML)}, 2026.
\newblock arXiv:2602.12147.

\bibitem[Ronneberger et~al.(2015)Ronneberger, Fischer, and
  Brox]{ronneberger2015unet}
Olaf Ronneberger, Philipp Fischer, and Thomas Brox.
\newblock {U-Net}: Convolutional networks for biomedical image segmentation.
\newblock In \emph{Medical Image Computing and Computer-Assisted Intervention},
  2015.

\bibitem[Runge et~al.(2023)Runge, Gerhardus, Varando, Eyring, and
  Camps-Valls]{runge2023causal}
Jakob Runge, Andreas Gerhardus, Gherardo Varando, Veronika Eyring, and Gustau
  Camps-Valls.
\newblock Causal inference for time series.
\newblock \emph{Nature Reviews Earth \& Environment}, 4:\penalty0 487--505,
  2023.

\bibitem[{Salesforce AI Research}(2026)]{gift2026snapshot}
{Salesforce AI Research}.
\newblock {GIFT-Eval} leaderboard results, 23 october 2026.
\newblock \url{https://github.com/SalesforceAIResearch/gift-eval/tree/cfaefe0},
  2026.

\bibitem[Salinas et~al.(2017)Salinas, Flunkert, and
  Gasthaus]{salinas2017deepar}
David Salinas, Valentin Flunkert, and Jan Gasthaus.
\newblock {DeepAR}: Probabilistic forecasting with autoregressive recurrent
  networks.
\newblock \emph{arXiv preprint arXiv:1704.04110}, 2017.

\bibitem[Shazeer(2020)]{shazeer2020glu}
Noam Shazeer.
\newblock {GLU} variants improve transformer.
\newblock \emph{arXiv preprint arXiv:2002.05202}, 2020.

\bibitem[Shchur et~al.(2025)Shchur, Ansari, Turkmen,
  et~al.]{shchur2025fevbench}
Oleksandr Shchur, Abdul~Fatir Ansari, Caner Turkmen, et~al.
\newblock fev-bench: A realistic benchmark for time series forecasting.
\newblock \emph{arXiv preprint arXiv:2509.26468}, 2025.

\bibitem[Su et~al.(2024)Su, Ahmed, Lu, Pan, Bo, and Liu]{su2024rope}
Jianlin Su, Murtadha Ahmed, Yu~Lu, Shengfeng Pan, Wen Bo, and Yunfeng Liu.
\newblock {RoFormer}: Enhanced transformer with rotary position embedding.
\newblock \emph{Neurocomputing}, 568:\penalty0 127063, 2024.

\bibitem[{The Forecasting Company}(2026)]{tfc2026t0gamma}
{The Forecasting Company}.
\newblock Introducing {t0-gamma}.
\newblock \url{https://www.theforecastingcompany.com/blog/t0-gamma/}, 2026.

\bibitem[{Walmart Competition Admin} and
  Cukierski(2014)]{walmart2014storesales}
{Walmart Competition Admin} and Will Cukierski.
\newblock {Walmart Recruiting -- Store Sales Forecasting}.
\newblock
  \href{https://www.kaggle.com/competitions/walmart-recruiting-store-sales-forecasting}{Kaggle},
  2014.

\bibitem[Winters(1960)]{winters1960forecasting}
Peter~R. Winters.
\newblock Forecasting sales by exponentially weighted moving averages.
\newblock \emph{Management Science}, 6\penalty0 (3):\penalty0 324--342, 1960.
\newblock \doi{10.1287/mnsc.6.3.324}.

\bibitem[Woo et~al.(2024)Woo, Liu, Kumar, Xiong, Savarese, and
  Sahoo]{woo2024moirai}
Gerald Woo, Chenghao Liu, Akshat Kumar, Caiming Xiong, Silvio Savarese, and
  Doyen Sahoo.
\newblock Unified training of universal time series forecasting transformers.
\newblock In \emph{International Conference on Machine Learning}, 2024.
\newblock arXiv:2402.02592.

\bibitem[Yang et~al.(2022)Yang, Hu, Babuschkin, et~al.]{yang2022mup}
Greg Yang, Edward~J. Hu, Igor Babuschkin, et~al.
\newblock Tensor programs {V}: Tuning large neural networks via zero-shot
  hyperparameter transfer.
\newblock \emph{arXiv preprint arXiv:2203.03466}, 2022.

\bibitem[Yule(1927)]{yule1927periodicities}
G.~Udny Yule.
\newblock On a method of investigating periodicities in disturbed series, with
  special reference to {Wolfer's} sunspot numbers.
\newblock \emph{Philosophical Transactions of the Royal Society of London,
  Series A}, 226:\penalty0 267--298, 1927.
\newblock \doi{10.1098/rsta.1927.0007}.

\bibitem[Zhang and Sennrich(2019)]{zhang2019rmsnorm}
Biao Zhang and Rico Sennrich.
\newblock Root mean square layer normalization.
\newblock In \emph{Advances in Neural Information Processing Systems},
  volume~32, 2019.

\end{thebibliography}

\clearpage
\appendix
\counterwithin{figure}{section}
\counterwithin{table}{section}
\renewcommand{\thefigure}{\thesection\arabic{figure}}
\renewcommand{\thetable}{\thesection\arabic{table}}
\section{Public datasets used for pretraining}
\label{app:real-corpus}

All real datasets used to train \timehv are publicly available under the terms listed in Table~\ref{tab:real-corpus}. We excluded data overlapping with the evaluation sets of fev-bench, GIFT-Eval, and TIME~\citep{qiao2026time} from training.

\begin{table}[htbp]
\centering
\caption{Public training data sources for \timehv and their terms of use~\citep{h2o2026timeh2ocard}.}
\label{tab:real-corpus}
\begin{tabular}{@{}ll@{}}
\toprule
Source & Terms \\
\midrule
\texttt{autogluon/chronos\_datasets} & Per-dataset licenses \\
\texttt{Salesforce/GiftEvalPretrain} & Apache 2.0 \\
\texttt{Salesforce/lotsa\_data} & Apache 2.0 \\
\texttt{hq-bench/quito-corpus} & CC BY 4.0 \\
\texttt{Dingdong-Inc/FreshRetailNet-LT} & CC BY 4.0 \\
Azure Functions 2019 trace & CC BY 4.0 \\
Iowa Liquor Sales & Iowa Open Data terms \\
BLS Average Prices & Public domain \\
\bottomrule
\end{tabular}
\end{table}

\FloatBarrier
\section{Pareto front on fev-bench}
\label{app:model-size}

\begin{figure}[!htbp]
  \centering
  \includegraphics[width=\linewidth]{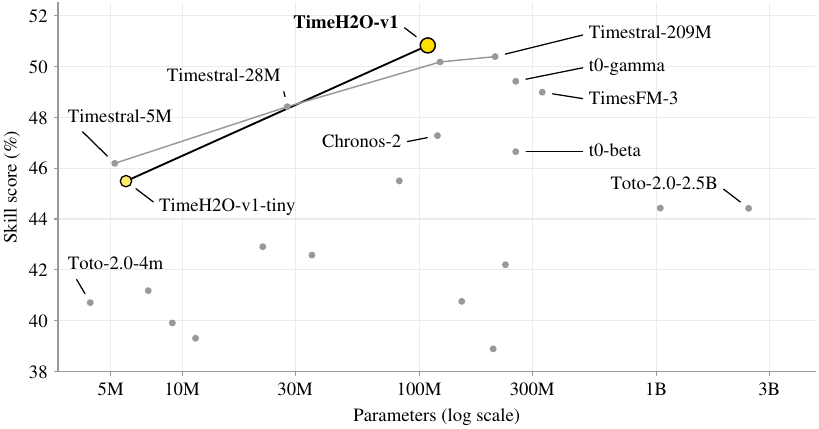}
  \caption{Skill score and parameter count of models in the 23 October 2026 fev-bench snapshot~\citep{fev2026snapshot}. Toto-2.0-4m, Timestral-5M, Timestral-28M, and \timehv form the Pareto front.}
  \label{fig:efficiency}
\end{figure}

\end{document}